\documentclass{article} 
\usepackage{iclr2027_conference,times}

\usepackage{amsmath,amsfonts,bm}

\def\eqref#1{equation~\ref{#1}}

\def\1{\bm{1}}

\DeclareMathAlphabet{\mathsfit}{\encodingdefault}{\sfdefault}{m}{sl}
\SetMathAlphabet{\mathsfit}{bold}{\encodingdefault}{\sfdefault}{bx}{n}

\usepackage{hyperref}
\usepackage{url}
\usepackage{graphicx}
\usepackage{booktabs}
\usepackage{float}
\usepackage{amssymb}
\usepackage{amsthm}
\usepackage{xcolor}

\title{CoCo-Alpha: Continual Co-Evolving Long-Horizon Agentic On-Policy Self-Distillation for Alpha Mining}

\author{
Gaochen Wu$^{1}$ \quad Yuehan Jin$^{2,3}$ \quad Junhui Liu$^{4}$ \\
\textbf{Dingbin Huang$^{1,2,5}$ \quad Hengyu Zhang$^{6}$ \quad Yu Lei$^{7}$ \quad Min Yang$^{1,2,}$\thanks{Corresponding author.}} \\
$^{1}$Institute of Artificial Intelligence, Shenzhen University of Advanced Technology \\
$^{2}$Shenzhen Institutes of Advanced Technology, Chinese Academy of Sciences \\
$^{3}$University of Chinese Academy of Sciences \\
$^{4}$School of Management, Wuhan University of Technology \\
$^{5}$Shenzhen University \\
$^{6}$Department of Computer Science, Cornell University \\
$^{7}$Independent Researcher \\
\texttt{gaochen.thu@gmail.com}, \texttt{yh.jin@siat.ac.cn}, \\
\texttt{junhui\_liu@whut.edu.cn}, \texttt{suat26060434@stu.suat-sz.edu.cn}, \\
\texttt{hz827@cornell.edu}, \texttt{sean.yu.lei@gmail.com}, \\
\texttt{yangmin@suat-sz.edu.cn}
}

\iclrfinalcopy 
\begin{document}

\maketitle
\lhead{COCO-ALPHA}

\begin{abstract}
Alpha mining aims to discover valuable predictive signals from financial markets, yet
the high dimensionality, time-varying volatility, heavy-tailed, and low signal-to-noise ratio
of markets make it challenging to find profitable alphas that remain effective beyond the
period in which they are discovered. Existing LLM-based methods either
orchestrate frozen, typically proprietary LLMs in multi-agent frameworks,
accumulating experience in external memory rather than in model weights, or
train a single agent with reinforcement learning driven solely by sparse
trajectory-level rewards, which provide only coarse credit assignment over
long-horizon interactions. We propose \textsc{CoCo-Alpha}, a continual
co-evolving framework that formulates alpha mining as a
long-horizon agentic task with partially observable Markov decision processes and trains a single LLM agent through
interaction with the stock markets. \textsc{CoCo-Alpha} lets the agent analyze and summarize
its own agent--market interaction histories into genuine structural alpha-skills
and, conditioned on these alpha-skills, serve as its own teacher that provides
token-level dense supervision through on-policy self-distillation (OPSD). Jointly
optimized with group relative policy optimization (GRPO), the policy and the
alpha-skill researcher share parameters and thus co-evolve, while the deployed agent
requires no alpha-skill researcher, or external memory. On unseen test seeds in
the CSI500 market, \textsc{CoCo-Alpha}-4B, trained from Qwen3-4B-Thinking,
achieves an annualized excess return (AER) of $0.582$ within the evolution
window and retains an AER of $0.407$ with an information ratio (IR) of $3.657$
out of the window, where all single- and multi-agent baselines driven by
frontier LLMs such as Kimi-K3 and DeepSeek-V4-Pro suffer negative AER and IR.
\end{abstract}

\section{Introduction}
\label{sec:intro}

Alpha mining aims to discover predictive signals, known as \emph{alphas}, from
financial markets such as the stock market to forecast future asset returns,
and serves as a cornerstone of quantitative investment for stock selection,
portfolio construction, and risk management. In practice, alphas are commonly
expressed as formulaic expressions that combine operators with market features
such as price and volume, which are favored for their interpretability and ease
of deployment~\citep{kakushadze2016101}. However, discovering high-quality
profitable formulaic alphas remains challenging. Financial markets are characterized by
high dimensionality, time-varying volatility~\citep{engle1982autoregressive},
and a low signal-to-noise ratio, while the space of candidate expressions grows
combinatorially with the number of operators and features. Moreover, alphas
tend to decay as they become publicly known and crowded~\citep{mclean2016does},
so a useful alpha must be not only predictive but also reliable out of sample
and diverse from existing ones, which calls for the continual discovery of new
alphas. Manual alpha mining relies heavily on expert experience and is costly
to scale, motivating the development of automated alpha mining methods.

Automated alpha mining has evolved from genetic programming~\citep{zhang2020autoalpha}
and reinforcement learning over formula tokens~\citep{yu2023alphagen,zhu2025alphaqcm},
which search without semantic priors and cannot interpret the feedback they
receive, to agents built on large language models (LLMs) that bring financial
knowledge and reasoning into the search. Most LLM-based systems are multi-agent
frameworks~\citep{tang2025alphaagent,han2026quantaalpha,guo2026alphaprobe}, in
which the capability resides in elaborate orchestration while the LLM remains a
frozen, typically proprietary backbone. Their experience is accumulated in
external memory rather than in model weights, a single run issues hundreds to
thousands of LLM calls, and, as we show in Section~\ref{sec:main-results}, the
discovered alphas transfer poorly beyond the evolution window. Single-agent
methods that let one LLM carry out the full mining loop are likewise bounded by
their frozen backbone when used without training~\citep{li2024fama,yao2023react}.
More recently, several works train the agent itself with multi-turn
reinforcement learning~\citep{tang2026alphaagentevo,zhang2026quantevolver,jiang2026alphapilot},
internalizing market feedback in the model weights. However, these methods
optimize only a sparse outcome reward assigned to an entire long-horizon
trajectory. Such a scalar signal provides coarse credit assignment over tens of
reasoning and tool-calling turns, and the structural insights revealed by the
agent--market interaction history, such as which modifications improve a seed
alpha and why, are discarded after each rollout instead of being turned into
supervision for the policy.

To address these limitations, we propose \textsc{CoCo-Alpha}, a continual
co-evolving framework that trains a single LLM agent to mine alphas
through long-horizon interaction with the stock markets. Rather than relying on
orchestration around a frozen backbone, \textsc{CoCo-Alpha} internalizes structural mining insights directly in the weights of one agent. Its key idea is to let the
agent analyze and summarize its own agent--market interaction histories into
natural-language \emph{alpha-skills}, which capture the structural
modifications that improve a seed alpha, and to distill these skills back into
the policy as token-level dense supervision. Specifically, an alpha-skill
supervised fine-tuning (SFT) stage first equips the policy with the ability to
analyze long-horizon evolving trajectories and summarize structural alpha-skills. During
reinforcement learning, the policy generates alpha-skills from its own
on-policy rollouts in hindsight, and the same model, conditioned on these
skills, serves as a teacher that provides token-level guidance through
on-policy self-distillation (OPSD). Jointly optimized with trajectory-level
group relative policy optimization (GRPO)~\citep{shao2024deepseekmath}, OPSD
complements the sparse outcome reward with fine-grained credit assignment over
every reasoning and tool-calling turn. Because the policy and the alpha-skill
researcher share parameters, a better policy yields better skills, which in turn
provide better supervision, forming a continual co-evolving loop. At
deployment, the agent acts alone without any researcher, or external
memory.

We evaluate \textsc{CoCo-Alpha} on the \textsc{Alpha158} test seeds, which are
unseen during training, in the CSI500 market, both within the evolution window
of 2023 (a bearish market) and out of the window from February 2024 to December
2025 (a bullish market followed by an oscillating one), against single-LLM
agents and multi-LLM agent frameworks driven by frontier LLMs such as Kimi-K3
and DeepSeek-V4-Pro. Within the evolution window, \textsc{CoCo-Alpha}-4B
achieves the best AER of $0.582$ and IR of $5.433$, with an AER more than three
times that of the strongest baseline. More importantly, out of the window,
every baseline suffers negative AER and IR, whereas \textsc{CoCo-Alpha}-4B retains an AER of $0.407$,
about $70\%$ of its in-window AER, together with an IR of $3.657$ and the
smallest MDD of $-0.040$. Compared with its initialization Qwen3-4B-Thinking,
which degrades to an IR of $-2.537$ out of the window, these results show that
the gains stem from our training rather than the base model, and that a 4B
agent trained with \textsc{CoCo-Alpha} can surpass multi-agent frameworks built
on much larger proprietary LLMs.

Our contributions are summarized as follows:
\begin{itemize}
    \item We formulate alpha mining as a long-horizon agentic task
    with partially observable Markov decision processes and propose \textsc{CoCo-Alpha}, a continual co-evolving framework that
    internalizes structural mining alpha-skill insights in the weights of a single LLM agent,
    which acts alone at deployment without multi-agent orchestration, alpha-skill researcher, or external memory.
    \item We introduce alpha-skill-guided on-policy self-distillation, in which
    the agent summarizes its own agent--market interaction histories into
    natural-language alpha-skills and, conditioned on them, serves as its own
    teacher to provide token-level supervision. Jointly optimized with GRPO, it
    complements sparse trajectory-level rewards with dense credit assignment and
    enables the policy and the alpha-skill researcher to co-evolve.
    \item We construct \textsc{Alpha400}, an expert-curated alpha-evolution
    benchmark, and conduct extensive experiments against single-LLM and
    multi-LLM agent baselines driven by frontier LLMs. While all baselines
    suffer negative out-of-window AER and IR, \textsc{CoCo-Alpha}-4B achieves
    the best results both within and beyond the evolution window, with an
    out-of-window AER of $0.407$ and IR of $3.657$.
\end{itemize}

\section{Related Work}
\label{sec:related}

\paragraph{Multi-agent factor mining.}
Most LLM-based systems decompose quantitative research into roles.
Alpha-GPT~\citep{wang2023alphagpt} uses LLM agents to translate a researcher's
ideas into factor expressions and to summarize backtest results in a
human-in-the-loop workflow. RD-Agent(Q)~\citep{li2025rdagentquant} coordinates
research and development agents to jointly optimize factors and prediction
models, and \citet{kou2024automate} pair multimodal agents that propose alphas
with a dynamic weighting stage. AlphaAgent~\citep{tang2025alphaagent} chains an
idea agent, a factor agent, and an evaluation agent, and regularizes generation
with AST-based originality, hypothesis--factor alignment, and complexity
constraints to counter alpha decay. Later frameworks add explicit search over
the outputs of such pipelines, in the spirit of LLM-guided evolutionary program
search~\citep{romera2024funsearch}. QuantaAlpha~\citep{han2026quantaalpha}
treats each AlphaAgent-style mining run as a trajectory and evolves a
population of trajectories through mutation and crossover.
AlphaPROBE~\citep{guo2026alphaprobe} maintains a factor knowledge graph and asks
the LLM to refine parent factors retrieved by predictive quality, residual
correlation, and semantic similarity. In all of these systems the capability
resides in the orchestration (role prompts, workflows, populations, and graphs)
while the LLM is a frozen, typically proprietary backbone. Experience is
accumulated in external memory rather than in model weights, a single run
issues hundreds to thousands of LLM calls, and the fitness that drives the
search is often a proxy, such as the RankIC of a LightGBM model fitted on base
features plus the new factor, or full cross-sectional IC, rather than the
deployment objective. In our controlled comparison
(Section~\ref{sec:experiments}), wrapping the same backbone in these frameworks
does not consistently improve, and often degrades, out-of-window performance
relative to a single agent using that backbone.
AlphaDiverse~\citep{wang2026alphadiverse} is a notable exception that trains its
agents: it distills traces of an API-driven multi-agent system into local
Planner and Realizer models via supervised fine-tuning, then optimizes both
with joint GRPO. The multi-role decomposition and the dependence on teacher
traces remain.

\paragraph{Single-agent factor mining.}
A second line of work lets one LLM carry out the full mining loop.
Training-free variants rely on prompting and search.
FAMA~\citep{li2024fama} conditions the model on diverse in-context factors and
a chain of past mining experience. QuantAgent~\citep{wang2024quantagent}
improves through a knowledge base distilled from market feedback.
\citet{shi2025alphajungle} embed LLM refinement in Monte Carlo tree search
guided by backtest results, and Chain-of-Alpha~\citep{cao2026chainofalpha}
alternates a factor-generation chain with a factor-optimization chain.
General-purpose reflective prompt evolution such as
GEPA~\citep{agrawal2025gepa} can also be applied directly. The simplest such
agent is a ReAct-style~\citep{yao2023react} tool-calling loop: the model
proposes a factor, calls a backtest tool, reads the feedback, and revises. This
loop serves as our single-agent baseline. Because the model is frozen, these
agents are bounded by their backbone. In our experiments, small open models
often emit invalid or degenerate expressions, large proprietary reasoners
transfer poorly beyond the evolution window, and accumulated feedback lengthens
the context without changing the policy. Advances in reinforcement learning for
LLM reasoning~\citep{shao2024deepseekmath,guo2025deepseekr1} and agentic tool
use~\citep{jin2025searchr1,qian2025toolrl,wang2025ragen} have recently made it
possible to train the miner itself. AlphaAgentEvo~\citep{tang2026alphaagentevo}
trains a 4B agent with multi-turn GRPO to evolve a seed alpha, using a
hierarchical reward over tool validity, consistency with the seed, exploration,
performance, and sustained improvement. QuantEvolver~\citep{zhang2026quantevolver}
fine-tunes a miner LLM with GRPO on seed--window tasks with a
diversity--complementarity reward, and AlphaPilot~\citep{jiang2026alphapilot}
trains a multi-turn tool-using agent that maintains a factor pool, rewarded by
future-window IC. Unlike RL miners that learn from scratch over formula
tokens~\citep{yu2023alphagen,zhu2025alphaqcm}, these agents keep the LLM's
semantic prior while internalizing feedback in their weights.

\textsc{CoCo-Alpha} also belongs to this category: a single small agent,
\textsc{CoCo-Alpha}-4B trained from Qwen3-4B-Thinking~\citep{yang2025qwen3},
interacts with the market through exactly the same tool interface as our
prompted single-agent baselines, so that the performance differences between
them isolate the effect of training. Unlike prior trained miners that learn
solely from sparse trajectory-level rewards, \textsc{CoCo-Alpha} lets the agent
summarize its own completed trajectories into natural-language alpha-skills and,
conditioned on these skills, act as its own teacher that provides dense
token-level supervision through OPSD, jointly optimized with GRPO. Because the
policy and the alpha-skill researcher share parameters, allowing decision-making and dense supervision to co-evolve across
policy updates.

\section{Method}
\label{sec:method}

\subsection{Problem Formulation}
\label{sec:formulation}

Alpha mining is a fundamental and critical task of exploring valuable predictive
signals, i.e., alpha factors, from financial markets such as the stock market. Let $\mathrm{DSL}$ denote a
domain-specific language that defines the valid market variables,
cross-sectional operators, and composition rules. An alpha factor can be
expressed as a symbolic function $f \in \mathrm{DSL}$ mapping market features
$\mathbf{X}$ to factor values $z_f = f(\mathbf{X})$, which can be utilized for
predicting future asset returns.

In this work, we formulate alpha mining as a long-horizon agentic RL
task with partially observable Markov decision processes. At timestep $t$, the policy receives an observation or backtesting feedback $o_t$ from the stock market
environment and maintains an agent-market interaction context as follows
\begin{equation}
c_t = (o_0, a_0, o_1, a_1, \dots, o_t),
\label{eq:context}
\end{equation}
where $a_i$ denotes the policy-generated reasoning tokens and multiple executable backtesting tool calls, where each of tool calls represents an alpha factor in this work.
The agent generates the next action response according to
\begin{equation}
a_t \sim \pi_\theta(\cdot \mid c_t).
\label{eq:policy}
\end{equation}
One completed multi-turn strongly-coupled interaction trajectory is represented by
\begin{equation}
\tau = \{(o_t, a_t, r_t)\}_{t=0}^{T-1},
\label{eq:trajectory}
\end{equation}
with a task-level outcome $R(\tau) \in \mathbb{R}$. In agentic
financial market environments, $R(\tau)$ is sparse, noisy, and only becomes available after the trajectory is completed, such as a final task score. The
standard reinforcement learning objective is denoted by
\begin{equation}
\mathcal{L}(\theta) = \mathbb{E}_{\tau \sim \pi_\theta}\left[R(\tau)\right].
\label{eq:rl-objective}
\end{equation}
This formulation also shows the existing critical challenge that is still unsolved in long-horizon agentic RL: 
the agentic environments only provide sparse supervision at episodic-levels, offering limited guidance on which intermediate observations, actions, or tool calls should be reinforced, while the policy must learn from many token-level signals distributed throughout the long-horizon interaction 
history. Therefore, we introduce a token-level OPSD dense supervision using structural alpha-skills captured from completed evolving trajectories, encouraging the policy to continually explore long-tail pattern structures in the huge factor search space from the financial markets and continually lower the noise hidden in the alphas through the co-evolving loop between the alpha mining actor and the alpha-skill researcher, which is jointly optimized with trajectory-level outcome.

\subsection{Alpha-Skill SFT}
\label{sec:sft}

The SFT stage initializes the policy with the ability to research
long-horizon agent-market evolving interaction histories and capture genuinely structural innovation guidance as
alpha-skills for later constructing token-level OPSD supervision.

\paragraph{Alpha-evolving trajectory collection.}
We first collect an offline pool of long-horizon evolving trajectories using a base policy model without any structural innovation skills in the task prompt. Let
$\mathcal{Q}_{\mathrm{sft}} = \{f_j\}_{j=1}^{M}$ be a set of alpha-evolution SFT training tasks.
For each task prompt $f_j$, we sample $N$ rollouts from the base policy
$\pi_{\theta_{\mathrm{base}}}$:
\begin{equation}
\mathcal{T}_j = \{\tau_{j,n}\}_{n=1}^{N}, \qquad
\tau_{j,n} \sim \pi_{\theta_{\mathrm{base}}}(\cdot \mid f_j),
\label{eq:task-rollouts}
\end{equation}
which together form the evolving long-horizon trajectory pool
\begin{equation}
\mathcal{T} = \bigcup_{j=1}^{M} \mathcal{T}_j.
\label{eq:trajectory-pool}
\end{equation}
Each alpha-evolution trajectory $\tau_{j,n}$ records the task description, the sequence of
reasoning and tool call tokens (actions $a_t$), tool response tokens
(observations $o_t$), and rewards $r_t$ in Eq.~(\ref{eq:trajectory}), and the
final outcome $R(\tau_{j,n})$. Since no alpha-skill appears in the decision context during
collection, the SFT data are derived purely from ordinary interaction between
the agent and the market environment.

\paragraph{Alpha-skill abstraction.}
Given a completed long-horizon  trajectory $\tau \in \mathcal{T}$, an external researcher
$\mathrm{Researcher}_{\mathrm{ext}}$ summarizes a structural alpha-skill annotation
\begin{equation}
s_\tau = \mathrm{Researcher}_{\mathrm{ext}}(\tau),
\label{eq:skill-annotation}
\end{equation}
where $s_\tau$ denotes the alpha-skill captured from the trajectory $\tau$. For a
successful trajectory whose mined factors improve upon the seed factor, $s_\tau$
captures the reusable structural innovations that led to the improvement; for a
failed trajectory with syntax errors or factor degeneration, $s_\tau$ encodes corrective or avoidance guidance inferred
from the observed failure. We only keep the generated
alpha-skill annotation whose format is correct, and let $u_\tau \in \{0,1\}$ denote this
validity indicator. Therefore, the final annotated SFT dataset is
\begin{equation}
\mathcal{D}_{\mathrm{sft}} = \{(x_\tau, s_\tau) : \tau \in \mathcal{T},\ u_\tau = 1\},
\label{eq:sft-set}
\end{equation}
where $x_\tau$ is the serialized trajectory-research context and $s_\tau$ is the
corresponding annotated alpha-skill.

\paragraph{Alpha-skill SFT.}
We then fine-tune the base policy to capture the alpha-skill from a completed
multi-turn evolving trajectory. For each qualified SFT example
$(x_\tau, s_\tau) \in \mathcal{D}_{\mathrm{sft}}$, the policy is optimized with the
standard negative log-likelihood objective
\begin{equation}
\mathcal{L}_{\mathrm{sft}}(\theta) =
-\mathbb{E}_{(x_\tau, s_\tau) \sim \mathcal{D}_{\mathrm{sft}}}
\left[ \sum_{\ell=1}^{|s_\tau|}
\log \pi_\theta\left(s_{\tau,\ell} \mid x_\tau, s_{\tau,<\ell}\right) \right],
\label{eq:sft-loss}
\end{equation}
where $s_{\tau,\ell}$ is the $\ell$-th token of alpha-skill $s_\tau$. The fine-tuned checkpoint
$\theta_{\mathrm{sft}}$ later initializes the RL policy. During RL stage
(Section~\ref{sec:opsd-grpo}), the alpha-skill researcher is instantiated directly
from the current policy checkpoint at the beginning of each policy update, so the same model with different roles, i.e., actor and researcher, both acts in the market
environment under ordinary agentic interaction context and summarizes alpha-skills
from its completed multi-turn trajectories, allowing decision-making and alpha-skill supervision to co-evolve together.

\subsection{Continual Co-Evolving Long-Horizon Agentic OPSD}
\label{sec:opsd-grpo}

The second stage performs agentic RL augmented with a token-level OPSD signal.
Starting from the SFT checkpoint $\theta_{\mathrm{sft}}$, at the beginning of
each policy update, \textsc{CoCo-Alpha} freezes the current policy as $\pi_{\theta_{\mathrm{old}}}$. This snapshot both collects multi-turn
evolving trajectories in the market environment and instantiates the alpha-skill
researcher that analyzes and summarizes the completed trajectories into structural
alpha-skills. The trainable policy $\pi_\theta$, initialized from
$\pi_{\theta_{\mathrm{old}}}$, is then optimized jointly with the market-driven
GRPO objective and the alpha-skill OPSD objective, and the updated policy becomes the
snapshot for the next iteration. 

\paragraph{On-policy alpha-skill research.}
For each alpha-evolution prompt $f$, \textsc{CoCo-Alpha} samples a group of $N$
multi-turn strongly-coupled evolving trajectories with the frozen checkpoint $\pi_{\theta_{\mathrm{old}}}$. To further broaden exploration, at each turn $t$ the policy first analyzes and
reflects on the entire interaction history $c_t$ in Eq.~(\ref{eq:context}), and
then issues a set of $B$ parallel tool calls, each proposing a candidate alpha
factor.
\begin{equation}
\mathcal{T}_f = \left\{\tau_f^{(1)}, \tau_f^{(2)}, \dots, \tau_f^{(N)}\right\},
\qquad \tau_f^{(n)} \sim \pi_{\theta_{\mathrm{old}}}(\cdot \mid f).
\label{eq:rollout-group}
\end{equation}
For each completed trajectory $\tau_f^{(n)}$, we construct its
trajectory-research context $x_{\tau_f^{(n)}}$. The alpha-skill researcher instantiated from the
same policy snapshot then studies the completed trajectory and captures novel structural alpha-skill
\begin{equation}
s_f^{(n)} = \mathrm{Researcher}_{\theta_{\mathrm{old}}}\left(x_{\tau_f^{(n)}}\right),
\label{eq:onpolicy-skill}
\end{equation}
where $\mathrm{Researcher}_{\theta_{\mathrm{old}}}$ denotes the researcher role of the shared model.
Although the actor and the researcher share the same parameters at each update,
they play different roles: the actor interacts with the market environment to
mine alpha factors, while the researcher summarizes completed trajectories into
trajectory-level alpha-skills. The generated alpha-skill $s_f^{(n)}$ thus
provides reusable structural innovation guidance.

This shared parameterization forms the co-evolving loop of \textsc{CoCo-Alpha}.
Refreshing $\theta_{\mathrm{old}}$ changes both the trajectories rolled out by
the actor and the analysis of its trajectories performed by the researcher. Therefore,
the trajectory distribution and its alpha-skill dense supervision evolve together.

\paragraph{On-policy self-distillation (OPSD).}
\textsc{CoCo-Alpha} keeps the original on-policy actions fixed and re-scores them
under an alpha-skill-augmented context. Let $FC$ be the designed deterministic context
augmentation function that incorporates the captured alpha-skill into the
ordinary policy-market interaction context in Eq.~(\ref{eq:context}). At timestep $t$ of
trajectory $\tau_f^{(n)}$, the alpha-skill-augmented context is
\begin{equation}
\tilde{c}_{f,n,t} = FC\left(c_{f,n,t}, s_f^{(n)}\right).
\label{eq:skill-context}
\end{equation}

Two token-level log-probabilities are computed by the same policy on the same sampled
action tokens under different contexts. The first is the alpha-skill-conditioned teacher log-probability,
obtained by re-scoring the original sampled action under the alpha-skill-augmented
context:
\begin{equation}
T^{\mathrm{\alpha-skill}}_{f,n,t,\ell} =
\log \pi_\theta\left(a_{f,n,t,\ell} \mid \tilde{c}_{f,n,t}, a_{f,n,t,<\ell}\right),
\label{eq:teacher-logprob}
\end{equation}
where $a_{f,n,t,\ell}$ denotes the $\ell$-th token of the action $a_{f,n,t}$. The second is the ordinary student log-probability under the original
interaction context:
\begin{equation}
S^{\theta}_{f,n,t,\ell} =
\log \pi_\theta\left(a_{f,n,t,\ell} \mid c_{f,n,t}, a_{f,n,t,<\ell}\right).
\label{eq:student-logprob}
\end{equation}
Although both teacher and student branches share the same policy $\pi_\theta$, they are conditional on different contexts:
the teacher observes the structural alpha-skill to provide a detached training-time
signal, and the gradients flow only through the student branch. During
optimization, both teacher and student log-probability branches are evaluated with the current trainable policy
$\pi_\theta$. \textsc{CoCo-Alpha} computes the detached alpha-skill-induced log-probability gap on the student-sampled token:
\begin{equation}
\Delta_{f,n,t,\ell} =
\mathrm{sg}\left[T^{\mathrm{\alpha-skill}}_{f,n,t,\ell} - S^{\theta}_{f,n,t,\ell}\right],
\label{eq:logprob-shift}
\end{equation}
where $\mathrm{sg}[\cdot]$ represents the stop-gradient operator. The OPSD idea is to internalize privileged teacher supervision into a token-level trust weight,
while keeping the environment-driven GRPO objective unchanged. Following
SDAR~\citep{lu2026sdar}, \textsc{CoCo-Alpha} maps this gap to a token-level gate:
\begin{equation}
g_{f,n,t,\ell} = \sigma\left(\beta_{\mathrm{opsd}} \, \Delta_{f,n,t,\ell}\right),
\label{eq:gate}
\end{equation}
where $\sigma(\cdot)$ is the logistic sigmoid function so that every token-level confidence gate is smooth, differentiable, and naturally bounded in $(0, 1)$, and $\beta_{\mathrm{opsd}}$
controls the sharpness of the token-level gate between conservative attenuation and
strong activation. Therefore, a positive shift indicates that the
alpha-skill supports the sampled token and yields a larger gate, whereas a
negative gap attenuates the auxiliary supervision on that token.

The OPSD loss is defined as a confidence-gated sampled-token self-distillation
objective:
\begin{equation}
\mathcal{L}_{\mathrm{opsd}}(\theta) =
\mathbb{E}_{f,n,t,\ell}\left[ m_{f,n,t,\ell} \cdot g_{f,n,t,\ell} \cdot
\left(T^{\alpha-skill}_{f,n,t,\ell}
- S^{\theta}_{f,n,t,\ell}\right)\right],
\label{eq:opsd-loss}
\end{equation}
where $m_{f,n,t,\ell} \in \{0,1\}$ is the policy-generated target-token mask. Because both gap gating
$g_{f,n,t,\ell}$ and the teacher branch log-probability are detached, the teacher term
is constant with respect to $\theta$.

\paragraph{Co-evolving OPSD and GRPO joint training.}
In addition to OPSD, \textsc{CoCo-Alpha} optimizes the policy with a
market-driven GRPO objective~\citep{shao2024deepseekmath}. For each trajectory group
$\mathcal{T}_f$ rolled out under the same alpha-evolution prompt, we compute the trajectory-level group-relative advantage using the mean $\mu_f$ and standard deviation $\sigma_f$ of the
trajectory-level rewards assigned by the reward function in Section~\ref{sec:reward}:
\begin{align}
\mu_f &= \frac{1}{N}\sum_{i=1}^{N} R(\tau_f^{(i)}),
\label{eq:group-mean}\\
\sigma_f &= \sqrt{\frac{1}{N}\sum_{i=1}^{N}\bigl(R(\tau_f^{(i)}) - \mu_f\bigr)^{2}},
\label{eq:group-std}\\
A^{\mathrm{grpo}}_{f,n} &= \frac{R(\tau_f^{(n)}) - \mu_f}{\sigma_f + \epsilon},
\label{eq:traj-advantage}
\end{align}
where $\epsilon$ is a small constant for numerical stability.
The GRPO objective broadcasts this advantage to the valid target action tokens selected
by the mask $m_{f,n,t,\ell}$, weights it by the token-level probability ratio
between the current policy and the frozen sampling policy, and optimizes a
clipped surrogate loss with KL regularization:
\begin{equation}
\begin{aligned}
\mathcal{L}_{\mathrm{grpo}}(\theta)
&= -\mathbb{E}_{f,n,t,\ell}\Biggl[
m_{f,n,t,\ell}\,\min\Biggl(
\frac{\pi_{\theta}\!\left(a_{f,n,t,\ell} \mid c_{f,n,t}, a_{f,n,t,<\ell}\right)}
{\pi_{\theta_{\mathrm{old}}}\!\left(a_{f,n,t,\ell} \mid c_{f,n,t}, a_{f,n,t,<\ell}\right)}
\, A^{\mathrm{grpo}}_{f,n},\,
\\
&\qquad
\operatorname{clip}\!\biggl(
\frac{\pi_{\theta}\!\left(a_{f,n,t,\ell} \mid c_{f,n,t}, a_{f,n,t,<\ell}\right)}
{\pi_{\theta_{\mathrm{old}}}\!\left(a_{f,n,t,\ell} \mid c_{f,n,t}, a_{f,n,t,<\ell}\right)},\,
1-\epsilon_{\mathrm{clip}},\, 1+\epsilon_{\mathrm{clip}}\biggr)
\, A^{\mathrm{grpo}}_{f,n}
\Biggr)\Biggr]
\\
&\qquad
+ \beta_{\mathrm{KL}}\,
\mathbb{E}_{f,n,t,\ell}\Bigl[
m_{f,n,t,\ell}\, D^{(f,n,t,\ell)}_{\mathrm{KL}}
\Bigr],
\end{aligned}
\label{eq:grpo-loss}
\end{equation}
where $\epsilon_{\mathrm{clip}}$ is the clipping parameter, $\beta_{\mathrm{KL}}$ is
the KL regularization coefficient, and $D^{(f,n,t,\ell)}_{\mathrm{KL}}$ denotes the
token-level reverse Kullback--Leibler divergence between $\pi_\theta$ and
$\pi_{\theta_{\mathrm{old}}}$ over the vocabulary $\mathcal{V}$:
\begin{equation}
\begin{aligned}
D^{(f,n,t,\ell)}_{\mathrm{KL}}
&= D_{\mathrm{KL}}\Bigl(
\pi_{\theta}\!\left(\cdot \mid c_{f,n,t}, a_{f,n,t,<\ell}\right)
\,\Big\|\,
\pi_{\theta_{\mathrm{old}}}\!\left(\cdot \mid c_{f,n,t}, a_{f,n,t,<\ell}\right)
\Bigr)
\\
&= \sum_{v \in \mathcal{V}}
\pi_{\theta}\!\left(v \mid c_{f,n,t}, a_{f,n,t,<\ell}\right)
\log
\frac{\pi_{\theta}\!\left(v \mid c_{f,n,t}, a_{f,n,t,<\ell}\right)}
{\pi_{\theta_{\mathrm{old}}}\!\left(v \mid c_{f,n,t}, a_{f,n,t,<\ell}\right)}.
\end{aligned}
\label{eq:token-kl}
\end{equation}
The final training objective combines environment-driven trajectory-level agentic GRPO with
structural alpha-skill token-level OPSD:
\begin{equation}
\mathcal{L}_{\mathrm{CoCo}}(\theta) =
\mathcal{L}_{\mathrm{grpo}}(\theta) +
\lambda_{\mathrm{opsd}}\, \mathcal{L}_{\mathrm{opsd}}(\theta),
\label{eq:joint-objective}
\end{equation}
where $\lambda_{\mathrm{opsd}}$ controls the strength of the auxiliary OPSD
signal. The GRPO term optimizes environment outcomes, whereas the OPSD loss
internalizes the effect of self-captured alpha-skills. The updated policy then
becomes $\pi_{\theta_{\mathrm{old}}}$ for the next iteration, closing the
co-evolving loop.

\paragraph{Continual evolving inference.}
At inference time, the deployed agent acts under the ordinary policy-market interaction
context with limited computational resource and realizes continual evolving inference by just setting the trajectory evolving turns, requiring no alpha-skill augmented prompt:
\begin{equation}
a_t \sim \pi_\theta(\cdot \mid c_t).
\label{eq:inference}
\end{equation}

It should be noted that \textsc{CoCo-Alpha} allows the loop between the alpha mining actor and the structural alpha-skill researcher to continually co-evolve during inference time if the computational resources are enough.

\subsection{Reward Function}
\label{sec:reward}

The episode-level outcome $R(\tau)$ that drives GRPO is a composite score over the
pool of factors produced in a rollout. Let $\mathrm{IR}(\cdot)$ denote the
backtested information ratio with transaction costs, and let
$f_{\mathrm{seed}}$ be the seed factor of the task with reference score
$\mathrm{IR}_{\mathrm{ref}}=\max\!\bigl(0,\mathrm{IR}(f_{\mathrm{seed}})\bigr)$.
Factors that differ only by constants are collapsed to a single skeleton before
scoring. External engine or transport failures are ignored and counted neither
as calls nor as failures.

The reward has the multiplicative--subtractive form
\begin{equation}
\begin{aligned}
R(\tau)
&= V(\tau)\, C(\tau)\,
\bigl(R_{\mathrm{expl}}(\tau)+R_{\mathrm{cons}}(\tau)+R_{\mathrm{perf}}(\tau)\bigr) \\
&\qquad - \eta\, n_{\mathrm{fail}}(\tau),
\end{aligned}
\label{eq:reward}
\end{equation}
where $\eta=0.02$ and $n_{\mathrm{fail}}(\tau)$ counts controllable failures
(syntax errors and degenerate factors; a repeated failure of the same class in
the same rollout is counted twice).

\paragraph{Validity and coverage.}
Writing $n_{\mathrm{syn}}$ and $n_{\mathrm{deg}}$ for the numbers of syntax and
degenerate failures,
\begin{equation}
V(\tau) = 0.7^{\,n_{\mathrm{syn}}}\, 0.85^{\,n_{\mathrm{deg}}},
\qquad
C(\tau) = \min\!\Bigl(1,\ \frac{n_{\mathrm{valid}}(\tau)}{K}\Bigr),
\label{eq:validity-coverage}
\end{equation}
where $n_{\mathrm{valid}}(\tau)$ is the number of distinct valid skeletons and
$K{=}3$. Unlike a call-normalized success rate, $V(\tau)$ charges a fixed
geometric cost per failure regardless of how many tool calls the rollout makes,
and $C(\tau)$ prevents a single safe factor from collecting the full reward.

\paragraph{Quality-weighted exploration, consistency, and performance.}
Let $\mathcal{F}_{\mathrm{top}}$ be the top-$K$ distinct valid factors ranked by
$\mathrm{IR}$. Each factor $g\in\mathcal{F}_{\mathrm{top}}$ receives a quality
weight
\begin{equation}
w(g)=\sigma\!\Bigl(\frac{\mathrm{IR}(g)-\mathrm{IR}_{\mathrm{ref}}}{T}\Bigr),
\qquad T{=}0.5,
\label{eq:quality-weight}
\end{equation}
so only improvements over the seed earn novelty credit. Let
$\mathrm{sim}(g,\mathcal{S})$ denote the expression similarity of $g$ to a set
$\mathcal{S}$ of factors. Exploration and consistency are
\begin{equation}
\begin{aligned}
R_{\mathrm{expl}}(\tau)
&=
\frac{0.2}{K}
\sum_{g\in\mathcal{F}_{\mathrm{top}}}
w(g)\,
\Bigl(1-\mathrm{sim}\!\bigl(g,\{f_{\mathrm{seed}}\}\cup\mathcal{F}_{\mathrm{top}}\setminus\{g\}\bigr)\Bigr),
\\
R_{\mathrm{cons}}(\tau)
&=
\frac{0.2}{K}
\sum_{g\in\mathcal{F}_{\mathrm{top}}}
w(g)\,
\mathbf{1}\!\bigl\{0.1<\mathrm{sim}(g,\{f_{\mathrm{seed}}\})<0.9\bigr\},
\end{aligned}
\label{eq:expl-cons}
\end{equation}
so both terms are bounded by $0.2$. Performance rewards the best factor in the
rollout,
\begin{equation}
R_{\mathrm{perf}}(\tau)
=
\min\!\Bigl(
0.1\cdot\mathrm{softplus}\!\bigl(\mathrm{IR}_{\mathrm{best}}-\mathrm{IR}_{\mathrm{ref}}\bigr),\
0.5\Bigr)
\cdot\bigl(1+0.3\, s(\tau)\bigr),
\label{eq:perf-reward}
\end{equation}
where $s(\tau)\le 4$ is the streak of consecutive scored calls that each raise
the running best. Altogether, $R(\tau)$ pays for diverse, seed-relative
improvements while charging fixed costs for avoidable failures, aligning the
GRPO advantage in Eq.~(\ref{eq:traj-advantage}) with the objectives of alpha
mining.

\section{Experiments}
\label{sec:experiments}

\subsection{Setup}

\paragraph{Datasets.}
To fully and systematically evaluate alpha-evolving ability, we create an expert-curated
dataset AlphaOPD-3.5k, containing \textsc{AlphaSFT400} and \textsc{Alpha400},  in which \textsc{Alpha400} serves as an alpha-evolution
benchmark in this project and consists of 300 seed alphas for training, 50 for
validation, and 50 for in-distribution testing. In the main results, we focus on out-of-distribution generalization evaluation, and
incorporate \textsc{Alpha158}~\citep{yang2020qlib} as an alpha-evolving test seed set.

\paragraph{Backtesting environments.}
Backtesting is conducted on multiple classic market environments. In the main results, we mainly focus on the CSI300 and CSI500 markets spanning from January
2023 to December 2025 and covering both bearish and bullish market environments.
For model training, only the market data (2023-01-01 to 2024-01-01) is
used for policy evolving. For model evaluation, alpha-evolution experiments are
conducted on two distinct market temporal windows: 2023-01-01 to 2024-01-01 (bearish) and
2024-02-01 to 2025-12-31 (including bullish), with alphas from the test split used as
seeds. It should be noted that no market stocks or temporal-range information is disclosed through the
evaluation tool or the task prompt. We long at most the top $10\%$ of
stocks from the markets in each rebalancing period and set the rebalancing frequency to every $5$ trading days. 

\paragraph{Metrics.}
We use four predictive-power metrics to evaluate the performance of alpha
combinations: the Information Coefficient (\textbf{IC}), the Information
Coefficient Information Ratio (\textbf{ICIR}), the Rank Information Coefficient
(\textbf{RankIC}), and the Rank Information Coefficient Information Ratio
(\textbf{RankICIR}). IC measures the linear correlation between alpha values and
subsequent total returns, reflecting the overall predictive power of an alpha,
and ICIR quantifies the stability and temporal consistency of IC. RankIC and
RankICIR are analogous to IC and ICIR, respectively, but measure the monotonic
rather than linear relationship between the alpha and subsequent total returns.
In addition, we employ three performance indicators: the Information Ratio
(\textbf{IR}), the Annualized Excess Return (\textbf{AER}), and the Maximum
Drawdown (\textbf{MDD}). IR evaluates the risk-adjusted excess return, AER
measures the annualized excess cumulative return over a given period, and MDD
measures the largest peak-to-trough decline of the cumulative portfolio value
over the backtesting period, reflecting the downside risk of the strategy.

\begin{table}[H]
\centering
\caption{In-window results on the \textsc{Alpha158} test seeds in the CSI500
market, with the evolution window spanning from January 1, 2023 to January 1,
2024 (a bearish market). For MDD, values closer to zero are better. The best
result in each column is in \textbf{bold} and the second best is
\underline{underlined}. A dash (--) indicates that the backtest rejected the top-10
composite of Qwen3-1.7B, which is rankable on only 17 of the 49 rebalancing
days in 2023 (at least 20 are required).}
\label{tab:main-in-window}
\resizebox{\textwidth}{!}{%
\begin{tabular}{lc ccc cccc}
\toprule
Method & Trainable & AER$\uparrow$ & IR$\uparrow$ & MDD$\uparrow$ & IC$\uparrow$ & ICIR$\uparrow$ & RankIC$\uparrow$ & RankICIR$\uparrow$ \\
\midrule
\multicolumn{9}{l}{\textit{Single-LLM agents}} \\
Kimi-K3 & $\times$ & 0.126 & 2.358 & -0.018 & 0.0280 & 2.953 & 0.0378 & 3.595 \\
DeepSeek-V4-Pro & $\times$ & 0.059 & 1.468 & \underline{-0.016} & 0.0155 & 1.649 & 0.0214 & 1.977 \\
Qwen3-1.7B (thinking mode) & $\times$ & -- & -- & -- & -- & -- & -- & -- \\
Qwen3-4B-Thinking & $\times$ & 0.070 & 0.936 & -0.045 & 0.0322 & 1.952 & 0.0445 & 3.081 \\
\midrule
\multicolumn{9}{l}{\textit{Multi-LLM agents}} \\
AlphaAgent (Kimi-K3) & $\times$ & 0.099 & 1.430 & -0.039 & 0.0442 & 1.734 & 0.0797 & 3.391 \\
AlphaAgent (DeepSeek-V4-Pro) & $\times$ & 0.050 & 0.691 & -0.056 & 0.0346 & 1.809 & 0.0613 & 3.078 \\
QuantaAlpha (Kimi-K3) & $\times$ & 0.046 & 0.498 & -0.060 & 0.0450 & 2.042 & 0.0752 & 3.604 \\
QuantaAlpha (DeepSeek-V4-Pro) & $\times$ & 0.145 & 1.463 & -0.045 & 0.0554 & 1.935 & 0.0971 & 3.363 \\
AlphaPROBE (Kimi-K3) & $\times$ & 0.191 & 3.665 & -0.018 & 0.0478 & 3.720 & 0.0560 & 4.487 \\
AlphaPROBE (DeepSeek-V4-Pro) & $\times$ & 0.178 & 1.820 & -0.043 & 0.0453 & 1.523 & 0.0819 & 3.129 \\
\midrule
\multicolumn{9}{l}{\textit{Ours (single-LLM agent)}} \\
CoCo-Alpha-4B (v6) & $\checkmark$ & 0.419 & 4.943 & -0.028 & 0.0893 & \underline{6.146} & 0.0912 & \textbf{5.183} \\
CoCo-Alpha-4B (v7) & $\checkmark$ & \underline{0.431} & \underline{5.187} & -0.018 & \underline{0.0914} & 5.120 & \underline{0.1050} & 4.742 \\
CoCo-Alpha-4B (v8p1) & $\checkmark$ & 0.210 & 3.696 & \textbf{-0.015} & 0.0659 & 4.585 & 0.0814 & 4.672 \\
CoCo-Alpha-4B (v8p2) & $\checkmark$ & \textbf{0.582} & \textbf{5.433} & -0.021 & \textbf{0.1166} & \textbf{6.171} & \textbf{0.1163} & \underline{4.988} \\
\bottomrule
\end{tabular}%
}
\end{table}

\paragraph{Baselines.}
We compare \textsc{CoCo-Alpha} with two categories of baselines.
\textbf{Single-LLM agents} follow exactly the same tool-calling workflow as
\textsc{CoCo-Alpha}, i.e., iteratively proposing an alpha, backtesting it, reading the
feedback, and refining it, with $5$ rounds per seed alpha and at most $6$ tool
calls per round, and optimize single-alpha IR. We instantiate this agent with
two frontier closed-source LLMs, Kimi-K3 and DeepSeek-V4-Pro (with high
reasoning effort), and two open-source LLMs, Qwen3-1.7B (thinking mode) and
Qwen3-4B-Thinking~\citep{yang2025qwen3}, the latter being the initialization of
CoCo-Alpha-4B.
\textbf{Multi-LLM agents} orchestrate multiple LLM roles under a much larger
search budget. AlphaAgent~\citep{tang2025alphaagent} iterates a
hypothesis--alpha--backtest--feedback loop with complexity and redundancy
regularization; QuantaAlpha~\citep{han2026quantaalpha} further applies
trajectory-level mutation and crossover across multiple research directions;
and AlphaPROBE~\citep{guo2026alphaprobe} navigates an alpha knowledge graph and
rewrites parent alphas into child alphas selected by ICIR, residual
correlation, and semantic similarity. Each multi-LLM baseline is run with both
Kimi-K3 and DeepSeek-V4-Pro as the backbone under its original search budget.
None of the baselines is trained. All methods evolve the same seed alphas, and
for each method the top-10 alphas ranked by in-window IR are combined with
equal weights after z-score normalization.

\subsection{Main Results}
\label{sec:main-results}

Table~\ref{tab:main-in-window} reports the in-window results on the
\textsc{Alpha158} test seeds, which are unseen during training, in the CSI500
market from January 1, 2023 to January 1, 2024, a bearish period. Overall, all
methods are effective in this period, and CoCo-Alpha-4B (v8p2) leads across the
board. Specifically, all methods with valid backtests achieve positive AER and
IC, indicating that they are able to discover effective alphas within the
evolution window. CoCo-Alpha-4B (v8p2) achieves the best AER ($0.582$), IR
($5.433$), IC ($0.1166$), ICIR ($6.171$), and RankIC ($0.1163$) among all
methods, and its AER is more than three times that of the strongest baseline,
AlphaPROBE with Kimi-K3 ($0.191$). Its RankICIR ($4.988$) is second only to
CoCo-Alpha-4B (v6) ($5.183$), and its MDD ($-0.021$) remains close to the best
value ($-0.015$). Notably, with only 4B parameters, \textsc{CoCo-Alpha} outperforms
multi-LLM agent frameworks driven by much larger LLMs such as Kimi-K3 and
DeepSeek-V4-Pro.

\begin{table}[H]
\centering
\caption{Out-of-window results on the \textsc{Alpha158} test seeds in the
CSI500 market from February 1, 2024 to December 31, 2025 (a bullish market in
2024 followed by an oscillating market in 2025). For MDD, values closer to
zero are better. The best result in each column is in \textbf{bold} and the
second best is \underline{underlined}.}
\label{tab:main-out-window}
\resizebox{\textwidth}{!}{%
\begin{tabular}{lc ccc cccc}
\toprule
Method & Trainable & AER$\uparrow$ & IR$\uparrow$ & MDD$\uparrow$ & IC$\uparrow$ & ICIR$\uparrow$ & RankIC$\uparrow$ & RankICIR$\uparrow$ \\
\midrule
\multicolumn{9}{l}{\textit{Single-LLM agents}} \\
Kimi-K3 & $\times$ & -0.039 & -0.509 & -0.146 & -0.0121 & -0.898 & -0.0082 & -0.552 \\
DeepSeek-V4-Pro & $\times$ & -0.058 & -0.755 & -0.169 & -0.0119 & -0.864 & -0.0072 & -0.476 \\
Qwen3-1.7B (thinking mode) & $\times$ & -0.093 & -0.724 & -0.176 & -0.0057 & -0.372 & -0.0286 & -1.504 \\
Qwen3-4B-Thinking & $\times$ & -0.207 & -2.537 & -0.407 & 0.0029 & 0.185 & 0.0090 & 0.532 \\
\midrule
\multicolumn{9}{l}{\textit{Multi-LLM agents}} \\
AlphaAgent (Kimi-K3) & $\times$ & -0.058 & -0.718 & -0.157 & 0.0127 & 0.497 & 0.0380 & 1.482 \\
AlphaAgent (DeepSeek-V4-Pro) & $\times$ & -0.059 & -0.679 & -0.194 & 0.0068 & 0.332 & 0.0417 & 1.940 \\
QuantaAlpha (Kimi-K3) & $\times$ & -0.155 & -1.584 & -0.225 & 0.0007 & 0.028 & 0.0266 & 0.950 \\
QuantaAlpha (DeepSeek-V4-Pro) & $\times$ & -0.154 & -1.477 & -0.285 & -0.0129 & -0.439 & 0.0330 & 1.000 \\
AlphaPROBE (Kimi-K3) & $\times$ & -0.066 & -0.953 & -0.179 & -0.0016 & -0.131 & 0.0014 & 0.103 \\
AlphaPROBE (DeepSeek-V4-Pro) & $\times$ & -0.189 & -2.037 & -0.317 & -0.0238 & -0.873 & 0.0121 & 0.414 \\
\midrule
\multicolumn{9}{l}{\textit{Ours (single-LLM agent)}} \\
CoCo-Alpha-4B (v6) & $\checkmark$ & \underline{0.123} & \underline{1.033} & \underline{-0.049} & 0.0207 & 1.486 & 0.0507 & 2.675 \\
CoCo-Alpha-4B (v7) & $\checkmark$ & 0.075 & 0.838 & -0.072 & \underline{0.0463} & \underline{2.575} & \textbf{0.0714} & \underline{3.364} \\
CoCo-Alpha-4B (v8p1) & $\checkmark$ & -0.042 & -0.550 & -0.115 & 0.0069 & 0.432 & 0.0122 & 0.658 \\
CoCo-Alpha-4B (v8p2) & $\checkmark$ & \textbf{0.407} & \textbf{3.657} & \textbf{-0.040} & \textbf{0.0761} & \textbf{4.251} & \underline{0.0617} & \textbf{3.948} \\
\bottomrule
\end{tabular}%
}
\end{table}

Table~\ref{tab:main-out-window} further reports the out-of-window results on
the \textsc{Alpha158} test seeds in the CSI500 market from February 1, 2024 to
December 31, 2025, which covers a bullish market in 2024 followed by an
oscillating market in 2025. This setting is out of distribution in terms of
both the seed alphas and the market regime. All baselines suffer negative AER
and IR, and most of them yield near-zero or even negative IC, indicating that
the alphas they discover overfit the evolution window and fail to generalize
to unseen market regimes. For instance, AlphaPROBE with Kimi-K3, the strongest
baseline in the evolution window, drops from an IR of $3.665$ to $-0.953$.
In contrast, CoCo-Alpha-4B (v8p2) achieves the best results on six of the seven
metrics, with an AER of $0.407$, an IR of $3.657$, an MDD of $-0.040$, an IC of
$0.0761$, an ICIR of $4.251$, and a RankICIR of $3.948$, while its RankIC
($0.0617$) is second only to CoCo-Alpha-4B (v7). Compared with its
initialization Qwen3-4B-Thinking, whose AER and IR are $-0.207$ and $-2.537$,
CoCo-Alpha-4B (v8p2) improves AER by $0.614$ and IR by $6.194$, demonstrating
that the gains stem from our training rather than the capacity of the base
model. We also observe that not all training variants generalize: v8p1
obtains a negative AER of $-0.042$, which highlights the importance of reward design
for out-of-distribution robustness.

\section{Conclusion}
\label{sec:conclusion}

We presented \textsc{CoCo-Alpha}, a continual co-evolving framework that
formulates alpha mining as an open-domain long-horizon agentic task and trains
a single small LLM agent through interaction with the stock market. By letting
the agent summarize its own interaction histories into natural-language
alpha-skills and distill them back into its policy through on-policy
self-distillation jointly with GRPO, \textsc{CoCo-Alpha} turns long-horizon
experience into dense token-level supervision and enables the policy and the
alpha-skill researcher to co-evolve, while the deployed agent requires no multi-agent
orchestration or external memory. Experiments on unseen test seeds in the
CSI500 market show that \textsc{CoCo-Alpha}-4B outperforms single- and
multi-agent baselines driven by frontier LLMs within the evolution window and,
more importantly, remains profitable out of the window, where all baselines
suffer negative returns. These results suggest that internalizing market
feedback in the weights of a small agent is a promising alternative to scaling
orchestration around frozen LLMs. Our study also has limitations: the
evaluation is conducted on the Chinese A-share market, and out-of-window
robustness remains sensitive to reward design. In future work, we plan to
extend \textsc{CoCo-Alpha} to more markets and asset classes, longer evaluation
periods, and the joint mining and combination of alpha portfolios.


\subsection*{AI Use Statement}
In this paper, large language models (LLMs) are used only for polishing paragraph
content, checking and revising grammar, and writing visualization code for some
experimental results during the paper writing process. All other parts of this
paper were completed by human authors, in particular the conception of research
ideas, the creation of figures, the conduct of experiments, and the recording of
experimental data.

\subsection*{Ethics Statement}
This work complies with the Code of Ethics. Our study does not involve
human subjects, and all experiments are conducted on historical market data of
publicly listed stocks, which contain no personally identifiable information.
Proprietary LLMs used as baselines are accessed through their official APIs in
accordance with their terms of service. Alpha mining is intended to support
quantitative research, and the reported results are obtained from backtests
that cannot fully reflect real-world factors such as market impact, liquidity
constraints, and future regime changes. They should therefore not be regarded
as investment advice, and practitioners should conduct independent validation
and risk management before any deployment. Moreover, widespread adoption of
similar automatically mined alphas may increase strategy crowding and
correlated trading behavior, and we encourage responsible use with appropriate
risk controls. Finally, by training a single small model instead of issuing
hundreds to thousands of calls to large proprietary LLMs per run,
\textsc{CoCo-Alpha} reduces inference cost and the associated energy
consumption at deployment.

\subsection*{Reproducibility Statement}
We have made efforts to ensure the reproducibility of our results. The
problem formulation, including the agent--market interaction context, the
trajectory representation, and the learning objective, is given in
Section~\ref{sec:formulation}. The alpha-skill SFT stage, covering trajectory
collection, alpha-skill abstraction, data filtering, and the training
objective, is described in Section~\ref{sec:sft}. The co-evolving training
stage is specified in Section~\ref{sec:opsd-grpo}, where we give the complete
formulations of on-policy alpha-skill research, the teacher and student
log-probabilities, the token-level gate, the OPSD loss, the group-relative
advantage, the GRPO loss with its token-level KL regularization, and the joint
objective. Section~\ref{sec:reward} provides the full reward function together
with all of its constants. The datasets, train/validation/test splits,
backtesting markets and time windows, portfolio construction and rebalancing
rules, evaluation metrics, and baseline protocols, including the number of
rounds, the tool-call budget, and the alpha combination procedure, are
detailed in Section~\ref{sec:experiments}. \textsc{CoCo-Alpha}-4B is trained
from the publicly available Qwen3-4B-Thinking~\citep{yang2025qwen3}, and the
\textsc{Alpha158} seed set is publicly available through
Qlib~\citep{yang2020qlib}. We will release the code, together with the training hyperparameters, prompt
templates, and DSL specification, as well as the AlphaOPD-3.5k dataset and the
trained checkpoints upon publication.


\bibliography{references}
\bibliographystyle{iclr2027_conference}

\end{document}